\documentclass[letterpaper]{article} 
\usepackage{aaai2027}  
\usepackage[hyphens]{url}  
\usepackage{graphicx} 
\usepackage{natbib}  
\usepackage{caption} 
\usepackage{algorithm}
\usepackage{algorithmic}
\usepackage[utf8]{inputenc} 
\usepackage[T1]{fontenc}    
\usepackage{url}            
\usepackage{booktabs}       
\usepackage{amsfonts}       
\usepackage{nicefrac}       
\usepackage{microtype}      
\usepackage{xcolor}         
\usepackage{amsmath}
\usepackage{amssymb}
\usepackage{bm}
\usepackage{booktabs} 
\usepackage{graphicx}
\usepackage{multirow}

\newcommand{\gain}[1]{\textcolor{blue}{\scriptsize(+#1)}}
\newcommand{\cost}[1]{\textcolor{red}{\scriptsize(+#1)}}

\usepackage{newfloat}
\usepackage{listings}
\DeclareCaptionStyle{ruled}{labelfont=normalfont,labelsep=colon,strut=off} 
\floatstyle{ruled}
\newfloat{listing}{tb}{lst}{}
\floatname{listing}{Listing}

\usepackage{booktabs}

\title{AAAI Press Formatting Instructions \\for Authors Using \LaTeX{} --- A Guide}
\author{
    Written by AAAI Press Staff\textsuperscript{\rm 1}\thanks{With help from the AAAI Publications Committee.}\\
    AAAI Style Contributions by Peter Patel Schneider,
    Sunil Issar,\\
    J. Scott Penberthy,
    George Ferguson,
    Hans Guesgen,
    Francisco Cruz\equalcontrib\corresponding,
    Marc Pujol-Gonzalez\equalcontrib\corresponding
}
\affiliations{
    \textsuperscript{\rm 1}Association for the Advancement of Artificial Intelligence\\

    1101 Pennsylvania Ave, NW Suite 300\\
    Washington, DC 20004 USA\\
    proceedings-questions@aaai.org
}

\title{SpatialAfford: Unified Spatial Context Parsing for 3D Affordance Grounding}
\author {
    Zengran Wang\textsuperscript{\rm 1, \rm 2},
    Huiqun Wang\textsuperscript{\rm 1, \rm 2}\setcounter{footnote}{1}\footnote{Corresponding author.}\setcounter{footnote}{0},
    Chunjie Wang\footnote{Chunjie Wang and Xiao Liu are independent researchers.},
    Xiao Liu\footnotemark[1]\setcounter{footnote}{2},
    Di Huang\textsuperscript{\rm 1, \rm 2, \rm 3}
}
\affiliations {
    \textsuperscript{\rm 1} State Key Laboratory of Complex and Critical Software Environment, Beihang University, Beijing, China\\
    \textsuperscript{\rm 2} School of Computer Science and Engineering, Beihang University, Beijing, China\\
    \textsuperscript{\rm 3} Zhejiang Industrial Big Data and Robot Intelligent System Key Laboratory, Hangzhou Innovation Institute, Beihang University, Hangzhou, China \\
    \{wangzr333, hqwangscse, dhuang\}@buaa.edu.cn
}

\begin{document}

\maketitle

\begin{abstract}


3D affordance grounding aims to localize fine-grained actionable regions in 3D scenes from natural-language instructions. It remains challenging due to spatial ambiguity among similar entities and localization uncertainty caused by sparse, irregular, and partially visible affordance regions. Existing methods primarily exploit scene context for target identification, leaving its role in subsequent affordance localization underexplored. To address these challenges, we propose SpatialAfford, a unified scene-centric framework for zero-shot 3D affordance grounding. SpatialAfford introduces a contextual view curation module that organizes multi-view observations into 3D entity groups and curates relation-consistent views through semantic and spatial reasoning. It then employs a hierarchical affordance localization module that leverages intermediate 3D affordance hypotheses to guide targeted re-observation and progressive refinement across real and rendered views. By integrating both modules, SpatialAfford improves both target disambiguation and fine-grained affordance localization. Extensive experiments on SceneFun3D demonstrate that SpatialAfford achieves state-of-the-art performance, validating its effectiveness. Code is available at \url{https://github.com/LandDreamer/SpatialAfford}.

\end{abstract}
\section{Introduction}

Embodied agents have advanced rapidly in recent years and are increasingly being deployed in the physical world~\citep{embodied2,embodied3,Qwen-robotmanip, pi0.7}. Reliable operation in complex real-world environments requires precise and dependable physical interactions. Affordance grounding, which refers to the task of localizing action-relevant object properties or functional parts~\citep{embodied5, embodied4}, has therefore become a fundamental component of effective embodied interaction~\citep{affordvla,PALM}.

Unlike classical object grounding, which focuses on localizing entire objects, affordance grounding aims to identify the specific object properties or parts that enable a given action. This task becomes particularly challenging in 3D scenes because actionable regions must be inferred not only from visual appearance but also from object geometry, spatial context, and functional relationships among objects. 
Moreover, affordance regions are often fine-grained, spatially sparse, and only partially visible from certain viewpoints, requiring agents to reason over scene-level spatial context and complementary observations rather than isolated views.

Effective 3D affordance grounding requires both scene-level spatial understanding and fine-grained localization. On the one hand, natural-language instructions may refer to one of multiple semantically similar entities. Resolving such \textit{spatial ambiguity} requires reasoning over inter-entity relations and cross-view consistency. On the other hand, affordance regions may vary substantially in location, shape, and scale. This \textit{distributional uncertainty} makes it difficult to reliably identify fine-grained actionable regions.

\begin{figure}[t]
    \centering
    \includegraphics[width=\linewidth]{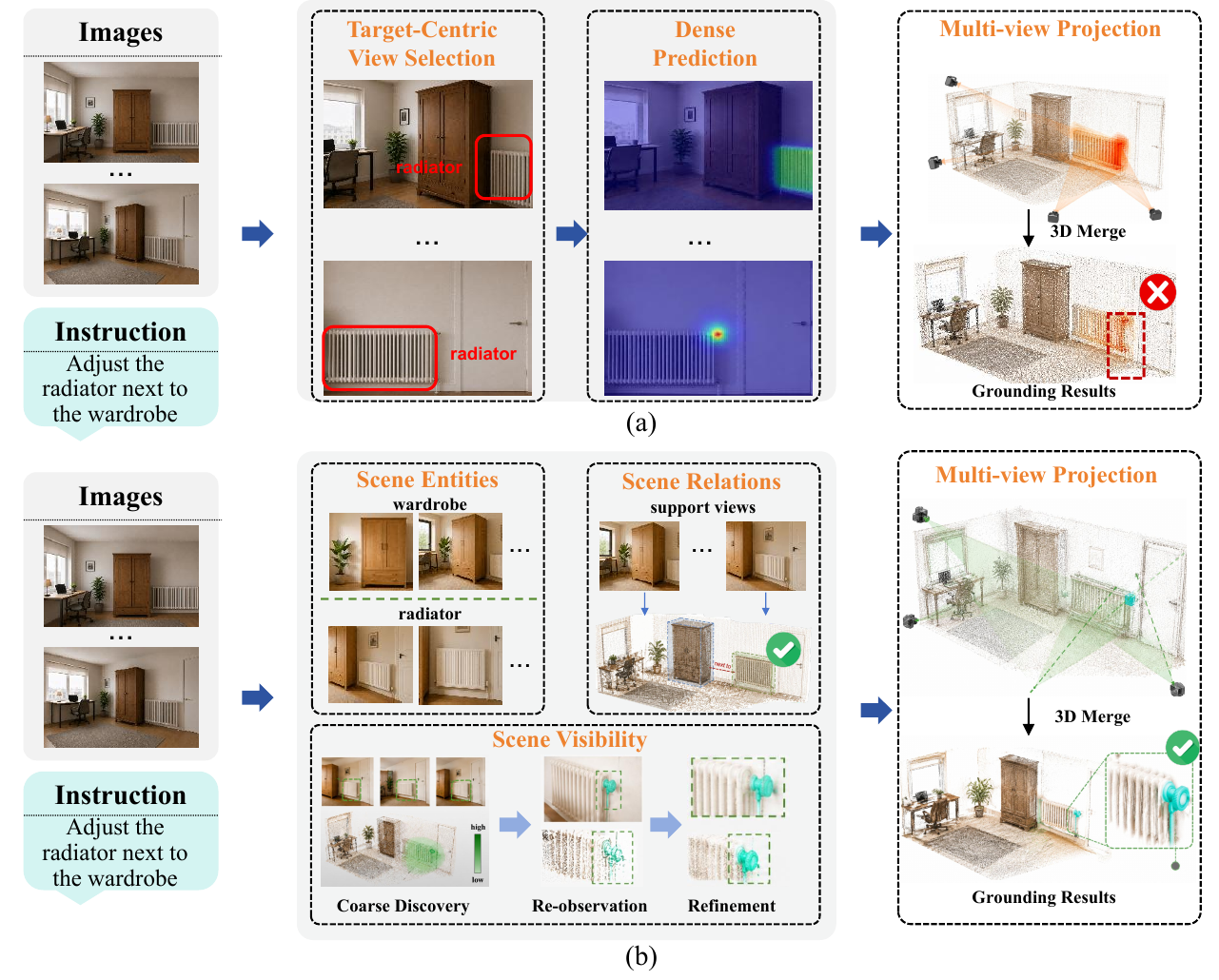}
\caption{
Comparison of (a) target-centric and (b) scene-centric formulations for 3D affordance grounding. Target-centric methods localize affordances around retrieved targets, whereas the scene-centric formulation exploits scene-level spatial cues for more reliable localization.
}
    \label{fig:intro_paradigm}
\end{figure}

As an emerging task, existing 3D affordance grounding methods have largely evolved from mainstream 2D approaches~\citep{2daff0,2daff1,2daff3,2daff2} and commonly follow a \textit{target-centric formulation}. Given a task instruction, existing methods first identify the functional target or its associated object and retrieve target-relevant views or proposals using open-vocabulary segmentation~\citep{owlv2,yoloworld,sam3} or VLM-based relevance filtering~\citep{gpt4,gemini,qwen3vl}. They then transfer the resulting predictions to 3D through multi-view aggregation~\citep{fun3du,thinkafford,unifunc3d} or refine them using local geometric features~\citep{tasa}. 
Although these efforts establish effective 2D-to-3D grounding pipelines, they remain limited in resolving spatially ambiguous targets and localizing sparsely distributed affordance regions.

Recent methods have begun to incorporate scene-level context through scene graphs~\citep{t-funs3d} or in-scene spatial memory~\citep{affordmem} to improve target identification and disambiguation. However, such context is primarily used to determine the target instance, while subsequent affordance localization remains centered on target-local observations. This separation prevents scene-level spatial cues from consistently guiding the grounding process, limiting their ability to resolve spatially ambiguous targets and irregularly distributed affordance regions in a unified manner.


To address these challenges, we propose a \textit{scene-centric formulation} that integrates scene-level spatial reasoning with progressive affordance localization. Specifically, we introduce a Contextual View Curation (CVC) module that resolves spatial ambiguity through cross-view entity association and inter-entity relation verification, providing context-consistent observations for subsequent affordance localization. We further develop a Hierarchical Affordance Localization (HAL) module that leverages contextual observations and intermediate 3D affordance hypotheses to guide targeted re-observation and progressive refinement across real and rendered views. By integrating these two components, we propose SpatialAfford, a unified zero-shot framework for scene-centric 3D affordance grounding. Extensive experiments on SceneFun3D demonstrate that SpatialAfford achieves state-of-the-art performance, validating its effectiveness.

Our contributions are summarized as follows.

\begin{itemize}
\item We propose SpatialAfford, a unified zero-shot pipeline that integrates scene-level spatial reasoning and fine-grained localization for 3D affordance grounding.

\item We introduce Contextual View Curation (CVC) and Hierarchical Affordance Localization (HAL), which respectively curate instruction-relevant multi-view observations and refine affordance localization from coarse to fine levels.

\item Extensive experiments on SceneFun3D demonstrate that SpatialAfford achieves state-of-the-art performance across all settings.

\end{itemize}

\section{Related work}

\subsection{MLLM-driven 3D Scene Perception}

With the rapid development of MLLMs~\citep{gpt4,gemini,qwen3vl,seed15,molmo,step3-vl,qwen3.5-omni} in image-based perception and reasoning~\citep{refcoco,mme,mmbench}, increasing efforts have extended their semantic understanding and grounding capabilities to 3D scene perception tasks, including open-vocabulary 3D segmentation~\citep{scannet200,scannet++} and 3D visual grounding~\citep{referit3d,scanrefer}. Since most MLLMs are primarily trained on 2D visual inputs, existing approaches typically bridge the modality gap by coupling image-based reasoning with 3D geometric representations. View-centric methods~\citep{ovir3d,opentrack3d} select task-relevant views, perform 2D grounding or segmentation, and lift the resulting predictions into 3D space. Proposal-centric methods~\citep{openmask3d,zsVG3D,seeground,spazer,openground}, by contrast, generate class-agnostic 3D proposals using pretrained segmentation networks~\citep{mask3d} and employ MLLMs to rank, match, or verify them against language instructions.

Despite their effectiveness, both formulations confine MLLM reasoning to either 2D observations or precomputed 3D proposals. Consequently, scene geometry and inter-object spatial relations are not explicitly integrated into the reasoning process, limiting their ability to resolve targets that require scene-level spatial understanding.

\subsection{3D Affordance Grounding}

3D affordance grounding aims to localize actionable regions that enable specific interactions. SceneFun3D~\citep{scenefun3d} established the first large-scale benchmark for this task, providing functional interaction annotations across high-resolution 3D scenes. Existing methods broadly follow a \textit{target-centric formulation}, first identifying the task-relevant object or instance and then localizing its functional region.


Early methods predominantly follow a view-centric pipeline. Fun3DU~\citep{fun3du} decomposes instructions into a parent object and its functional element, selects views based on parent-object visibility, and segments functional regions using a VLM and a promptable segmentor. The masks are then lifted into 3D and consolidated through multi-view agreement. ThinkAfford~\citep{thinkafford} first identifies task-relevant targets and then reasons over affordance-centric proposals for fine-grained localization. TASA~\citep{tasa} combines task-aware 2D detection with local 3D geometric refinement to improve mask coherence. UniFunc3D~\citep{unifunc3d} treats the MLLM as an active observer, performing coarse-to-fine spatiotemporal grounding to select informative frames. More recent methods incorporate scene-level structures for target reasoning. T-FunS3D~\citep{t-funs3d} constructs an open-vocabulary scene graph to retrieve task-relevant instances, while AFFORDMEM~\citep{affordmem} organizes candidate instances and spatial relations into an in-scene memory. AffordBot~\citep{affordbot} instead uses an MLLM to reason over projected 3D element candidates conditioned on task instructions.

Despite these advances, target reasoning and fine-grained localization remain largely separate. Existing methods primarily exploit scene context for target identification, leaving its role in subsequent localization underexplored. Consequently, spatial ambiguity and localization uncertainty remain insufficiently addressed.

\section{Methods}

\begin{figure*}[t]
    \centering
    \includegraphics[width=\textwidth]{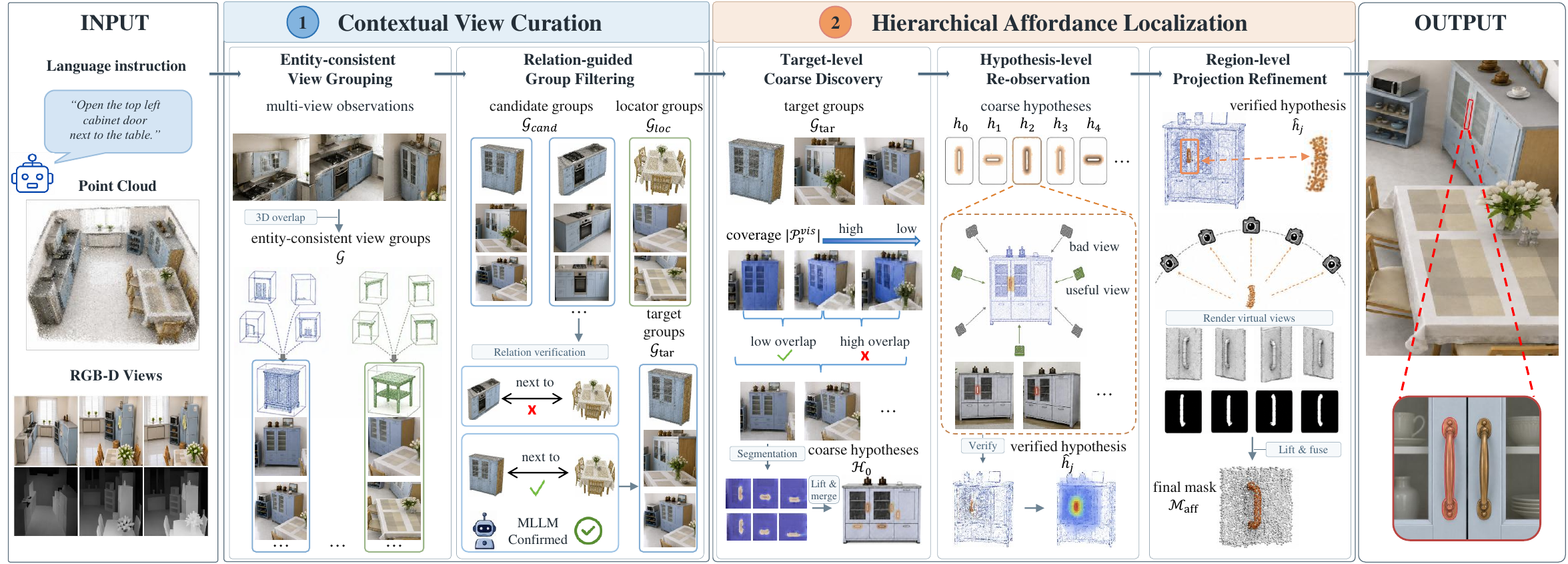}
    \caption{
    The pipeline of SpatialAfford. Given a natural-language instruction, a reconstructed 3D scene, and calibrated RGB-D observations, SpatialAfford first applies Contextual View Curation (CVC) to identify instruction-relevant target entities through scene-level spatial reasoning. Hierarchical Affordance Localization (HAL) then progressively discovers, re-observes, and refines actionable regions to produce a fine-grained 3D affordance mask.
    }
    \label{fig:framework}
\end{figure*}

\subsection{Formulation}

Let $\mathcal{X}=\{\mathbf{x}_i\}_{i=1}^{N}$ denote a reconstructed 3D scene represented as a point cloud, where $\mathbf{x}_i\in\mathbb{R}^{3}$ is a 3D point. The scene is associated with a set of calibrated RGB-D observations $\mathcal{V}=\{v_t\}_{t=1}^{T}$, where
\begin{equation}
v_t =
\left(
\mathbf{I}_t,
\mathbf{D}_t,
\mathbf{K}_t,
\mathbf{T}_t
\right)
\end{equation}
contains an RGB image $\mathbf{I}_t$, an aligned depth map $\mathbf{D}_t$, camera intrinsics $\mathbf{K}_t$, and camera pose $\mathbf{T}_t$. 

Given a natural-language instruction $s$, 3D affordance grounding aims to localize the action-relevant region in $\mathcal{X}$ that enables the instructed interaction. We formulate the output as a point-wise binary affordance mask:
\begin{equation}
\mathbf{y}
=
f(\mathcal{X},\mathcal{V},s),
\qquad
\mathbf{y}\in\{0,1\}^{N},
\end{equation}
where $y_i=1$ indicates that point $\mathbf{x}_i$ belongs to the target affordance region, and $y_i=0$ otherwise. Unlike classical object grounding, which localizes an entire object, this task requires identifying both the instruction-relevant entity and the fine-grained region that supports the specified interaction.

\subsection{Contextual View Curation}

Contextual View Curation (CVC) resolves spatial ambiguity by organizing multi-view observations according to scene entities and their spatial relations. It consists of two stages: Entity-consistent View Grouping and Relation-guided Group Filtering. The former associates observations of the same physical entity across views, while the latter filters candidate groups according to the spatial relation constraints. 

\noindent \textbf{Entity-consistent View Grouping.}
Given an instruction $s$, we first employ an LLM to decompose its spatial-semantic content into a set of relational tuples:
\begin{equation}
\mathcal{C}_{s}
=
\left\{
\left(
o_{\mathrm{tar}}^{m},
o_{\mathrm{loc}}^{m},
r^{m}
\right)
\right\}_{m=1}^{M},
\end{equation}
where $o_{\mathrm{tar}}^{m}$ denotes a candidate target object, $o_{\mathrm{loc}}^{m}$ denotes a contextual locator object, and $r^{m}$ denotes their spatial relation. We further define the parsed target and locator categories as
\begin{equation}
\mathcal{O}_{\mathrm{tar}}
=
\left\{
o_{\mathrm{tar}}^{m}
\right\}_{m=1}^{M},
\qquad
\mathcal{O}_{\mathrm{loc}}
=
\left\{
o_{\mathrm{loc}}^{m}
\right\}_{m=1}^{M}.
\end{equation}

The extracted object names are used as text prompts for SAM3~\citep{sam3} to segment corresponding objects in sampled RGB frames. Each predicted 2D mask is lifted into the global 3D coordinate system using the aligned depth map and camera parameters. Observations with incomplete depth measurements or excessively small mask areas are discarded.

We then associate same-category observations across views according to their voxelized 3D overlap. Two observations are considered to depict the same physical entity when their semantic labels match and their voxelized 3D IoU exceeds a threshold $\tau_{\mathrm{grp}}$. The resulting connected components form a set of entity-consistent view groups:
\begin{equation}
\mathcal{G}
=
\left\{
g_k
\right\}_{k=1}^{K},
\qquad
g_k =
\left(
c_k,
\mathcal{P}_k,
\mathcal{Q}_k
\right),
\end{equation}
where $c_k$ is the semantic category of group $g_k$, $\mathcal{P}_k$ denotes its aggregated 3D support, and $\mathcal{Q}_k\subseteq\mathcal{V}$ contains its supporting views. Candidate target groups are selected according to the parsed target categories:
\begin{equation}
\mathcal{G}_{\mathrm{cand}}
=
\left\{
g_k\in\mathcal{G}
\mid
c_k\in\mathcal{O}_{\mathrm{tar}}
\right\}.
\end{equation}
This grouping process consolidates fragmented observations of the same entity and defines the search space for subsequent relation-guided filtering.

\noindent  \textbf{Relation-guided Group Filtering.}
The candidate set may contain multiple semantically similar entities, while the instruction typically refers to only a specific instance. For example, a scene may contain several drawers, but the instruction may refer to the drawer below a television. We therefore evaluate each candidate group according to the inter-entity relations parsed from the instruction.

For each relational tuple
$\left(o_{\mathrm{tar}}^{m},o_{\mathrm{loc}}^{m},r^{m}\right)$,
we retrieve the corresponding locator groups:
\begin{equation}
\mathcal{G}_{\mathrm{loc}}^{m}
=
\left\{
g_j\in\mathcal{G}
\mid
c_j=o_{\mathrm{loc}}^{m}
\right\}.
\end{equation}
For a candidate target group $g_i\in\mathcal{G}_{\mathrm{cand}}$ and a locator group $g_j\in\mathcal{G}_{\mathrm{loc}}^{m}$, we examine their shared supporting views:
\begin{equation}
\mathcal{Q}_{ij}
=
\mathcal{Q}_i
\cap
\mathcal{Q}_j.
\end{equation}
Within each shared view, the target and locator observations are projected into a common coordinate system. A lightweight geometric verifier then determines whether their relative configuration satisfies the required relation $r^{m}$, such as left, right, above, below, front, or behind:
\begin{equation}
\phi_{r^{m}}
\left(
g_i,
g_j,
v
\right)
\in
\{0,1\},
\qquad
v\in\mathcal{Q}_{ij}.
\end{equation}
The relation-consistent views of candidate group $g_i$ are collected as
\begin{equation}
\mathcal{Q}_{i}^{+}
=
\bigcup_{m=1}^{M}
\bigcup_{g_j\in\mathcal{G}_{\mathrm{loc}}^{m}}
\left\{
v\in\mathcal{Q}_{ij}
\mid
\phi_{r^{m}}
\left(
g_i,
g_j,
v
\right)
=1
\right\}.
\end{equation}

Geometric verification may be affected by occlusion, reconstruction noise, or viewpoint ambiguity. We therefore employ an MLLM to re-evaluate each candidate using the instruction and its relation-consistent contextual views:
\begin{equation}
b_i
=
h_{\mathrm{MLLM}}
\left(
s,
g_i,
\mathcal{Q}_{i}^{+}
\right),
\qquad
b_i\in\{0,1\}.
\end{equation}
Finally, the verified candidates are retained as context-consistent target groups:
\begin{equation}
\mathcal{G}_{\mathrm{tar}}
=
\left\{
g_i\in\mathcal{G}_{\mathrm{cand}}
\mid
b_i=1
\right\}.
\end{equation}
The resulting $\mathcal{G}_{\mathrm{tar}}$ contains both the resolved target entities and their relation-consistent multi-view observations, which are subsequently used for hierarchical affordance localization.

\subsection{Hierarchical Affordance Localization}
\label{sec:aff_parsing}

Affordance regions are often sparse, irregularly distributed, and visible only from limited viewpoints, making localization from a fixed observation set unreliable. Hierarchical Affordance Localization (HAL) addresses this issue through a target-to-region hierarchy. It first discovers coarse affordance hypotheses from observations covering the complete target entity, then verifies each hypothesis using focused real views, and finally refines its local extent through complementary projected views.

\noindent \textbf{Target-level Coarse Discovery.}
At the target level, we select a compact set of representative views with broad and complementary coverage of each context-consistent target group. For each candidate view $v$, the aggregated 3D support of the target entity is projected onto the image plane, and depth-consistency checking is applied to obtain the visible target points $\mathcal{P}_{v}^{\mathrm{vis}}$. Candidate views are ranked according to their target coverage $|\mathcal{P}_{v}^{\mathrm{vis}}|$. Starting from the highest-ranked view, a candidate $v_t$ is retained if
\begin{equation}
\max_{u\in\mathcal{V}_{\mathrm{rep}}^{(t-1)}}
\operatorname{IoU}
\left(
\mathcal{P}_{v_t}^{\mathrm{vis}},
\mathcal{P}_{u}^{\mathrm{vis}}
\right)
\leq
\tau_{\mathrm{red}},
\end{equation}
where $\tau_{\mathrm{red}}$ controls view redundancy. This procedure yields a representative view set $\mathcal{V}_{\mathrm{rep}}$ that balances target coverage and viewpoint diversity.

For each selected view, an MLLM identifies potential action-relevant regions conditioned on the instruction and localized target entity. These predictions are converted into prompts for SAM to generate fine-grained 2D masks. The masks are then lifted into the global 3D coordinate system, and spatially overlapping predictions are merged into a set of coarse affordance hypotheses:
\begin{equation}
\mathcal{H}_{0}
=
\left\{
h_j^{(0)}
\right\}_{j=1}^{J},
\end{equation}
where each $h_j^{(0)}$ denotes a candidate affordance region within the target entity.

\noindent \textbf{Hypothesis-level Re-observation.}
Although target-level views provide broad coverage, they may not clearly reveal small or partially occluded affordance regions. We therefore narrow the observation scope from the complete target entity to each individual hypothesis. For a coarse hypothesis $h_j^{(0)}$, we retrieve calibrated RGB-D views in which it is sufficiently visible and close to the image center. These hypothesis-centered views provide clearer local evidence than the coverage-oriented observations used in the previous stage.

We reapply the MLLM--SAM pipeline to the selected views and lift the resulting masks into 3D, producing a set of re-observation results $\mathcal{R}_j$. Let $\mathcal{P}_r$ denote the affordance points predicted from result $r$, and $\mathcal{O}_r$ denote the scene points visible in the corresponding view. The visibility-normalized support ratio of point $\mathbf{x}_i$ is defined as
\begin{equation}
\ell_i^{(j)}
=
\frac{
\sum_{r\in\mathcal{R}_j}
\mathbb{I}
\left(
\mathbf{x}_i\in\mathcal{P}_r
\right)
}{
\sum_{r\in\mathcal{R}_j}
\mathbb{I}
\left(
\mathbf{x}_i\in\mathcal{O}_r
\right)
},
\end{equation}
where the ratio is evaluated only for points visible in at least one re-observation. The verified hypothesis is obtained as
\begin{equation}
\hat{h}_j
=
\left\{
\mathbf{x}_i
\;\middle|\;
\ell_i^{(j)}
\geq
\tau_{\mathrm{lift}}
\right\},
\end{equation}
where $\tau_{\mathrm{lift}}$ controls the required cross-view support. We further apply DBSCAN~\citep{dbscan} to remove scattered outliers and retain spatially coherent hypotheses.

\noindent \textbf{Region-level Projection Refinement.}
The verified hypotheses may remain incomplete because real observations are restricted by camera placement, occlusion, and limited local coverage. We therefore further narrow the spatial scope to each refined affordance region and sample virtual cameras around $\hat{h}_j$. Each camera is oriented toward the hypothesis center, and only rendered views with sufficient hypothesis visibility are retained.

In each selected view, the projected bounding box of $\hat{h}_j$ is used to prompt SAM, constraining segmentation to the local candidate region. The resulting masks are mapped back to 3D through stored pixel-to-point correspondences and fused using the same visibility-aware strategy, producing a refined region $\tilde{h}_j$. The final affordance mask is obtained by combining the verified and projection-refined hypotheses:
\begin{equation}
\mathcal{M}_{\mathrm{aff}}
=
\bigcup_{j}
\left(
\hat{h}_j
\cup
\tilde{h}_j
\right).
\end{equation}

Through this target-, hypothesis-, and region-level hierarchy, HAL progressively converts the target observations provided by CVC into the final 3D affordance mask.

\subsection{Framework}

As illustrated in Fig.~\ref{fig:framework}, SpatialAfford integrates Contextual View Curation (CVC) and Hierarchical Affordance Localization (HAL) into a unified scene-centric framework for 3D affordance grounding. Given a reconstructed 3D scene $\mathcal{X}$, calibrated RGB-D observations $\mathcal{V}$, and a natural-language instruction $s$, SpatialAfford first resolves the instruction-relevant target and curates context-consistent observations, and then progressively localizes its fine-grained affordance region.

Specifically, CVC parses the instruction into target objects, contextual locator objects, and their spatial relations. It then groups multi-view observations depicting the same physical entity and filters candidate target groups according to relation-consistent contextual evidence:
\begin{equation}
\mathcal{G}_{\mathrm{tar}}
=
f_{\mathrm{CVC}}
\left(
\mathcal{X},
\mathcal{V},
s
\right).
\end{equation}
Each group in $\mathcal{G}_{\mathrm{tar}}$ contains a resolved target entity, its aggregated 3D support, and the context-consistent views.

HAL takes these target groups as initialization and follows a target-to-region hierarchy. It first discovers coarse affordance hypotheses from representative target-level views, then verifies them through focused real-view re-observation, and finally completes their local extent using complementary rendered views. The final point-wise affordance mask is predicted as
\begin{equation}
\mathbf{y}
=
f_{\mathrm{HAL}}
\left(
\mathcal{X},
\mathcal{V},
s,
\mathcal{G}_{\mathrm{tar}}
\right),
\qquad
\mathbf{y}\in\{0,1\}^{N}.
\end{equation}

Through this two-stage design, SpatialAfford uses entity semantics and spatial relations to resolve target ambiguity, while exploiting intermediate 3D geometry and viewpoint visibility to progressively improve affordance localization.

\section{Experiment}

\begin{table*}[t]
\centering
\caption{
Main results on SceneFun3D.
$\mathrm{AP}_{25}$ and $\mathrm{AP}_{50}$ are official
IoU-thresholded instance-level AP metrics.
Metrics marked with $^{*}$ follow the legacy point-wise
precision/recall implementation used by prior works.
$\dagger$ denotes reproduced results.
}
\label{tab:main_results}
\resizebox{\textwidth}{!}{
\begin{tabular}{lcccccccccc}
\toprule
\multirow{2}{*}{Method} & \multirow{2}{*}{Zero-shot}
& \multicolumn{7}{c}{Validation Set}
& \multicolumn{2}{c}{Test Set} \\
\cmidrule(lr){3-9} \cmidrule(lr){10-11}
& & $\mathrm{AP}_{50}$ & $\mathrm{AP}_{25}$ & mIoU
& $\mathrm{AP}_{50}^{*}$ & $\mathrm{AP}_{25}^{*}$
& $\mathrm{AR}_{50}^{*}$ & $\mathrm{AR}_{25}^{*}$
& $\mathrm{AP}_{50}$ & $\mathrm{AP}_{25}$ \\
\midrule

OpenMask3D-F~\citep{scenefun3d}
& $\times$
& 8.0 & 17.5 & -- & -- & -- & -- & --
& -- & -- \\

TASA~\citep{tasa}
& $\times$
& -- & -- & 19.7 & 26.9 & 28.6 & -- & --
& -- & -- \\

AffordBot$^{\dagger}$~\citep{affordbot}
& $\times$
& 8.0 & 12.1 & 14.1 & 20.1 & 23.7 & 18.5 & 21.9
& -- & -- \\

ThinkAfford~\citep{thinkafford}
& $\times$
& 8.6 & 22.7 & -- & -- & -- & -- & --
& 4.4 & 15.0 \\
\midrule

OpenMask3D~\citep{openmask3d}
& $\checkmark$
& 0.0 & 0.0 & -- & -- & -- & -- & --
& -- & -- \\

LERF~\citep{lerf}
& $\checkmark$
& 4.9 & 11.3 & -- & -- & -- & -- & --
& -- & -- \\

Fun3DU~\citep{fun3du}
& $\checkmark$
& 6.4 & 17.3 & 15.2 & 16.9 & 33.3 & 38.2 & 46.7
& 3.6 & 8.8 \\

T-FunS3D~\citep{t-funs3d}
& $\checkmark$
& -- & -- & 15.7 & 17.8 & 34.5 & 35.8 & 46.9
& -- & -- \\

AFFORDMEM~\citep{affordmem}
& $\checkmark$
& -- & -- & 17.3 & 20.1 & 41.7 & 44.0 & 50.6
& -- & -- \\

UniFunc3D~\citep{unifunc3d}
& $\checkmark$
& -- & -- & 20.9 & 23.8 & 44.0 & 46.1 & 55.5
& -- & -- \\

SpatialAfford (Ours)
& $\checkmark$
& \textbf{13.4} & \textbf{27.1} & \textbf{24.8}
& \textbf{30.3} & \textbf{45.6}
& \textbf{49.2} & \textbf{56.9}
& \textbf{8.3} & \textbf{16.8} \\

\bottomrule
\end{tabular}
}
\end{table*}

\subsection{Experimental Setup}
\paragraph{Settings.}
For a comprehensive evaluation, we assess SpatialAfford on SceneFun3D~\citep{scenefun3d}, a real-world indoor benchmark for task-driven 3D affordance grounding, following prior work~\citep{fun3du,thinkafford,tasa,affordbot}. SceneFun3D provides high-resolution point clouds, calibrated RGB-D observations, natural-language task descriptions, and fine-grained masks of functional elements. Given a task description, the objective is to localize the corresponding actionable region in 3D rather than the entire contextual object. Following the standard evaluation protocol~\citep{thinkafford,scenefun3d}, we report results on both the validation split containing 30 scenes and the test split containing 85 scenes.

We report the official confidence-ranked instance-level metrics $\mathrm{AP}_{25}$ and $\mathrm{AP}_{50}$, where predictions are matched to ground-truth masks at 3D IoU thresholds of 0.25 and 0.50, respectively. We additionally report mIoU to measure the point-level overlap between predicted and ground-truth affordance regions. For comparison with prior methods~\citep{fun3du,tasa}, we also include the point-wise thresholding metrics $\mathrm{AP}_{25}^{*}$, $\mathrm{AP}_{50}^{*}$, $\mathrm{AR}_{25}^{*}$, and $\mathrm{AR}_{50}^{*}$.

\paragraph{Implementation Details.}
For each scene, we sample RGB-D frames at a stride of 5 to construct cross-view entity groups. Lifted observations are voxelized at a resolution of 0.16 m, and the 3D IoU threshold for cross-view association is set to $\tau_{\mathrm{grp}}=0.2$.

We use fixed view budgets across the three stages of HAL. Target-level coarse discovery selects up to 20 views per query based on target visibility and view redundancy, supplemented with partially visible views when necessary. Hypothesis-level re-observation selects two additional real views for each coarse hypothesis. The redundancy and lift-ratio thresholds are set to $\tau_{\mathrm{red}}=0.6$ and $\tau_{\mathrm{lift}}=0.7$, respectively. Region-level refinement renders nine target-centered views for each verified hypothesis, followed by DBSCAN with $\epsilon=0.02$ to remove scattered outliers. Each query produces one final 3D affordance prediction with a fixed confidence score of 1.0. Unless otherwise specified, Qwen3-VL-8B-Thinking~\citep{qwen3vl} is used as the default MLLM, and all experiments are conducted using four GPUs.



\subsection{Main Results}
 
We compare SpatialAfford with representative training-based methods~\citep{scenefun3d,tasa,affordbot,thinkafford} and zero-shot methods~\citep{openmask3d,lerf,fun3du,t-funs3d,affordmem,unifunc3d}. Since AffordBot~\citep{affordbot} originally adopts a different evaluation protocol, we re-evaluate its official implementation under the same protocol used for all methods and mark the reproduced results with $\dagger$. The quantitative results are summarized in Table~\ref{tab:main_results}.

SpatialAfford achieves the best overall performance across both the official instance-level metrics and the legacy point-wise metrics on the validation and test sets. Despite operating in a zero-shot setting, SpatialAfford surpasses the strongest training-based baseline, ThinkAfford, by 4.8 and 3.9 points in $\mathrm{AP}_{50}$ on the validation and test sets, respectively (13.4 vs.\ 8.6 and 8.3 vs.\ 4.4). Compared with the representative zero-shot method Fun3DU, SpatialAfford consistently achieves higher precision and recall, improving validation $\mathrm{AP}_{50}$ from 6.4 to 13.4 and $\mathrm{AR}_{50}$ from 38.2 to 49.2. SpatialAfford also consistently outperforms the more recent UniFunc3D, which similarly incorporates fine-grained spatial context, achieving higher mIoU (24.8 vs.\ 20.9) and $\mathrm{AR}_{50}$ (49.2 vs.\ 46.1). These results demonstrate the superiority of SpatialAfford in achieving accurate and complete 3D affordance localization.

\begin{table}[t]
\centering
\caption{
Component ablation on the SceneFun3D validation split. Each row incrementally adds one component to the preceding configuration. TCD, HRO, and RPR denote Target-level Coarse Discovery, Hypothesis-level Re-observation, and Region-level Projection Refinement in HAL, respectively.
}
\label{tab:module_ablation}

\begin{tabular}{@{}lccc@{}}
\toprule
Setting
& $\mathrm{AP}_{50}$
& $\mathrm{AP}_{25}$
& mIoU \\
\midrule
Baseline          & 5.2  & 16.5 & 13.8 \\
+ CVC             & 6.7  & 19.0 & 19.3 \\
+ HAL--\textit{TCD} & 7.4  & 21.7 & 21.1 \\
+ HAL--\textit{HRO} & 11.3 & 26.6 & 23.5 \\
+ HAL--\textit{RPR} & \textbf{13.4} & \textbf{27.1} & \textbf{24.8} \\
\bottomrule
\end{tabular}
\end{table}




\begin{table}[t]
\centering
\caption{
View budget analysis in HAL on the validation split.
Views denotes the average number of selected views.
}
\label{tab:view_budget}

\small
\renewcommand{\arraystretch}{1.05}
\setlength{\tabcolsep}{4.2pt}

\begin{tabular}{cccccc}
\toprule
TCD & HRO
& $\mathrm{AP}_{50}$
& $\mathrm{AP}_{25}$
& mIoU
& Views \\
\midrule
\multirow{3}{*}{5}
& 0 & 7.0  & 16.4 & 16.0 & 5.0  \\
& 1 & 9.4  & 21.3 & 19.6 & 7.9  \\
& 2 & 10.3 & 21.6 & 20.2 & 10.7 \\
\midrule
\multirow{3}{*}{10}
& 0 & 8.0  & 19.6 & 19.0 & 10.0 \\
& 1 & 10.9 & 22.8 & 21.6 & 14.8 \\
& 2 & 12.0 & 23.3 & 22.2 & 19.7 \\
\midrule
\multirow{3}{*}{20}
& 0 & 11.5 & 23.8 & 22.5 & 20.0 \\
& 1 & 12.5 & 25.0 & 23.7 & 28.3 \\
& 2 & \textbf{13.4} & \textbf{27.1} & \textbf{24.8} & 39.6 \\
\bottomrule
\end{tabular}
\end{table}






\begin{table*}[t]
\centering
\caption{
Ablation results with different MLLMs.
Time denotes the average inference time per query.
$\dagger$ denotes reproduced results.
}
\label{tab:ablation_mllm}
\resizebox{\textwidth}{!}{
\begin{tabular}{llcccccccc}
\toprule
Method & MLLM & $\mathrm{AP}_{50}$ & $\mathrm{AP}_{25}$ & mIoU
& $\mathrm{AP}_{50}^{*}$ & $\mathrm{AP}_{25}^{*}$
& $\mathrm{AR}_{50}^{*}$ & $\mathrm{AR}_{25}^{*}$ & Time \\
\midrule
Fun3DU$^{\dagger}$ & Molmo-8B
& 5.1 & 13.6 & 14.4 & 16.6 & 29.0 & 34.4 & 41.6 & 28s \\
SpatialAfford (Ours) & Molmo-8B
& 8.2 \gain{3.1} & 18.0 \gain{4.4} & 17.4 \gain{3.0}
& 17.1 \gain{0.5} & 32.1 \gain{3.1}
& 42.7 \gain{8.3} & 47.0 \gain{5.4} & 35s \cost{7s} \\
\midrule
Fun3DU$^{\dagger}$ & Qwen3-VL-8B
& 5.6 & 19.0 & 17.3 & 23.6 & 38.0 & 35.1 & 46.7 & 127s \\
SpatialAfford (Ours) & Qwen3-VL-8B
& 13.4 \gain{7.8} & 27.1 \gain{8.1} & 24.8 \gain{7.5}
& 30.3 \gain{6.7} & 45.6 \gain{7.6}
& 49.2 \gain{14.1} & 56.9 \gain{10.2} & 150s \cost{23s} \\
\midrule
Fun3DU$^{\dagger}$ & Qwen3-VL-32B
& 7.0 & 19.7 & 19.0 & 25.4 & 40.9 & 39.8 & 49.9 & 238s \\
SpatialAfford (Ours) & Qwen3-VL-32B
& 15.6 \gain{8.6} & 29.2 \gain{9.5} & 26.8 \gain{7.8}
& 33.7 \gain{8.3} & 48.1 \gain{7.2}
& 52.1 \gain{12.3} & 59.3 \gain{9.4} & 274s \cost{36s} \\
\bottomrule
\end{tabular}
}
\end{table*}

\begin{figure*}[t]
    \centering
    \includegraphics[width=\textwidth]{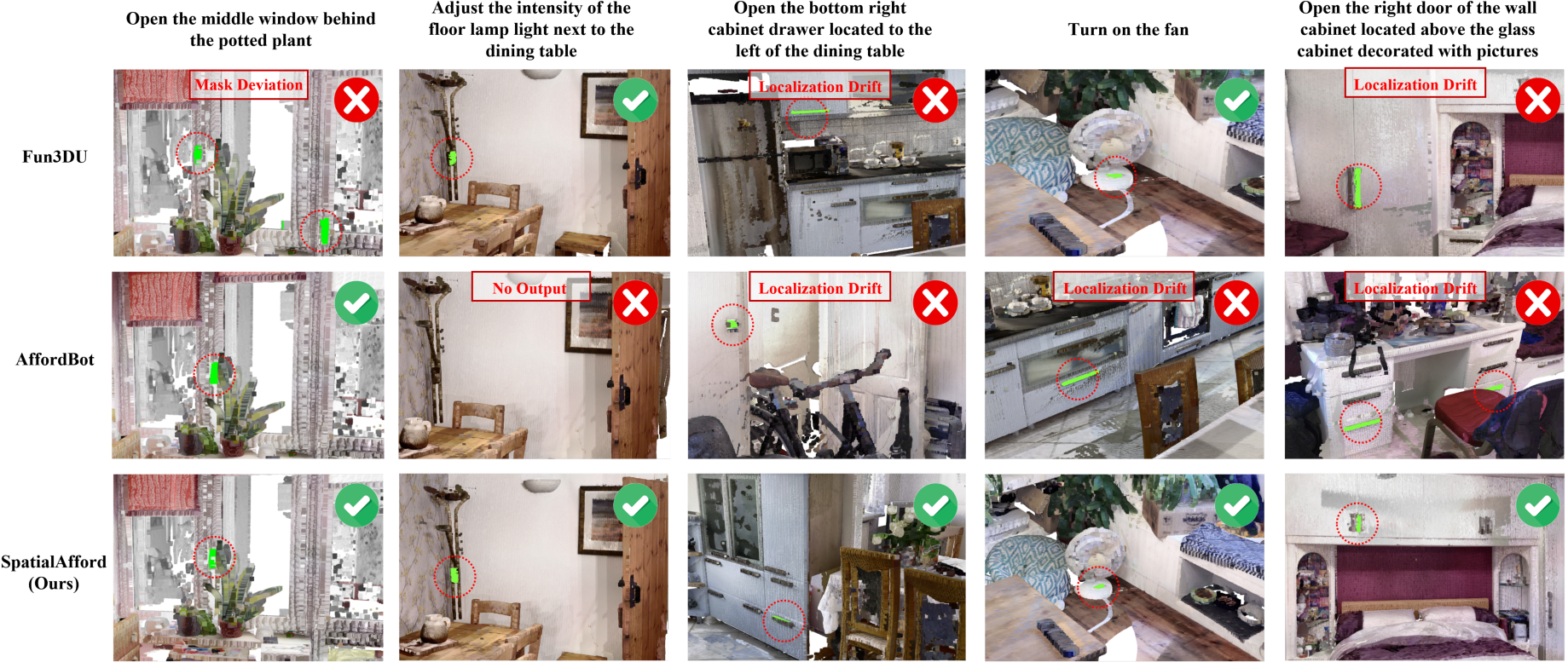}
    \caption{
    Qualitative comparison on SceneFun3D. In challenging cases, Fun3DU and AffordBot often exhibit Mask Deviation, Localization Drift, or No Output, whereas SpatialAfford more accurately identifies instruction-relevant targets and localizes complete, spatially coherent affordance regions.
    }
    \label{fig:qualitative_results}
\end{figure*}

\subsection{Ablation Studies}
\paragraph{Components.}
To investigate the contribution of each major component in SpatialAfford, we conduct incremental ablation studies on the SceneFun3D validation split. The results are reported in Table~\ref{tab:module_ablation}.

The baseline achieves 5.2 $\mathrm{AP}_{50}$ and 13.8 mIoU, reflecting the limitations of directly localizing affordance regions from uncurated observations. Introducing CVC improves these metrics to 6.7 and 19.3, respectively, demonstrating the benefit of context-aware target disambiguation and view curation. Adding TCD further increases performance to 7.4 $\mathrm{AP}_{50}$ and 21.1 mIoU by providing broader and more diverse target-level observations. HRO yields the largest gain, boosting $\mathrm{AP}_{50}$ to 11.3 and mIoU to 23.5, which validates the effectiveness of geometry-guided re-observation for refining coarse hypotheses. Finally, RPR improves the full model to 13.4 $\mathrm{AP}_{50}$ and 24.8 mIoU, showing that complementary rendered views further enhance the completeness and precision of affordance localization.


\paragraph{View Budgets.}

Since the view budget affects both localization accuracy and inference cost, we evaluate different combinations of TCD and HRO views in Table~\ref{tab:view_budget}. Increasing the TCD budget consistently improves all metrics by providing broader and more complementary target-level coverage. For example, without HRO, increasing TCD from 5 to 20 views improves $\mathrm{AP}_{50}$ from 7.0 to 11.5, $\mathrm{AP}_{25}$ from 16.4 to 23.8, and mIoU from 16.0 to 22.5. With a fixed TCD budget, introducing HRO further improves performance by providing focused local observations for verifying and refining each coarse hypothesis. Under 10 TCD views, increasing HRO from 0 to 2 improves $\mathrm{AP}_{50}$ from 8.0 to 12.0 and mIoU from 19.0 to 22.2. Similar improvements are observed under the other TCD budgets, confirming the complementary roles of broad target-level discovery and focused hypothesis-level re-observation. The best performance is achieved using 20 TCD and 2 HRO views, reaching 13.4 $\mathrm{AP}_{50}$, 27.1 $\mathrm{AP}_{25}$, and 24.8 mIoU with an average of 39.6 selected views. We therefore adopt this configuration as the default setting.

\paragraph{Base Model.}

To evaluate the generalization of SpatialAfford across different base MLLMs, we instantiate the framework with Molmo-8B~\citep{molmo}, Qwen3-VL-8B-Thinking, and Qwen3-VL-32B-Thinking~\citep{qwen3vl}. We compare against Fun3DU, the strongest open-source baseline that supports different MLLM backends, under matched segmentation settings and the same official evaluation protocol. The results are reported in Table~\ref{tab:ablation_mllm}.

SpatialAfford consistently outperforms Fun3DU across all MLLM backends and evaluation metrics. With Molmo-8B, it improves $\mathrm{AP}_{50}$, $\mathrm{AP}_{25}$, and mIoU by 3.1, 4.4, and 3.0 points, respectively. The gains become more pronounced with stronger backends: SpatialAfford improves $\mathrm{AP}_{50}$ by 7.8 points with Qwen3-VL-8B and 8.6 points with Qwen3-VL-32B, while increasing mIoU by 7.5 and 7.8 points, respectively. Similar improvements are observed in recall, including gains of 14.1 and 12.3 points in $\mathrm{AR}_{50}^{*}$ with the two Qwen3-VL models, indicating more complete affordance localization. Although SpatialAfford introduces additional inference costs of 7, 23, and 36 seconds, these overheads are accompanied by substantial and consistent accuracy gains. Moreover, the widening performance gap with stronger MLLMs suggests that SpatialAfford can better exploit improved semantic and spatial reasoning capabilities, demonstrating its scalability across different model capacities.

\subsection{Qualitative Results}


We further provide qualitative comparisons between SpatialAfford and representative open-source state-of-the-art methods in Fig.~\ref{fig:qualitative_results}. Existing methods frequently suffer from target confusion, missed detections, and inaccurate mask localization. Although they may identify visually plausible regions, they often select the wrong instance, overlook small actionable parts, or produce masks that deviate from the actual affordance region. In contrast, SpatialAfford first resolves the instruction-relevant entity through contextual view curation and then progressively discovers, verifies, and refines its actionable region through hierarchical affordance localization. Consequently, SpatialAfford produces more accurate 3D affordance masks, even in the challenging scenes.



\section{Conclusion}


In this work, we proposed SpatialAfford, a unified scene-centric framework for zero-shot 3D affordance grounding. SpatialAfford introduces Contextual View Curation to resolve target ambiguity through entity semantics and spatial relations, and Hierarchical Affordance Localization to progressively discover, verify, and refine actionable regions. By jointly leveraging target context and region visibility, SpatialAfford improves target disambiguation and fine-grained affordance localization. Experiments on SceneFun3D demonstrate state-of-the-art performance across evaluation settings and MLLM backbones, validating its effectiveness and flexibility.

\noindent\textbf{Limitations.}
Despite its effectiveness, SpatialAfford incurs additional computational overhead from repeated view selection and MLLM inference and remains sensitive to calibration errors and reconstruction noise.
Future work will explore more efficient architectures and robust spatial representations.

\section*{Acknowledgments}
This work is supported by the National Key Research and Development Plan (2024YFB3309302), the Ningbo Science and Technology Project (No.2025Z058), the Research Program of State Key Laboratory of Complex and Critical Software Environment, and the Fundamental Research Funds for the Central Universities.
\bibliography{ref}


\newpage

\appendix

\section{A. Additional Implementation Details}

\subsection{Geometric Relation Pre-filtering}

CVC employs lightweight geometric rules to pre-filter relation-inconsistent observations before MLLM-based verification. Rather than querying the MLLM for every candidate relation, we first remove clearly invalid candidates using geometric cues from calibrated RGB-D observations.

The relations \textit{left}, \textit{right}, \textit{front}, \textit{behind}, \textit{near}, \textit{next to}, \textit{between}, \textit{above}, and \textit{below} are evaluated using image-plane geometry and available depth observations. For \textit{left} and \textit{right}, we compare the horizontal ordering of projected bounding-box centers while requiring sufficient vertical overlap. For \textit{above} and \textit{below}, we compare their vertical ordering while requiring horizontal overlap. The \textit{front} and \textit{behind} relations are estimated from median valid depths within the corresponding bounding boxes. For \textit{near} and \textit{next to}, we assess the proximity of jointly visible entities in the same image.
Unlike these pairwise relations, \textit{between} involves two locator entities. We check whether the target lies between two locators in the same view. If this check fails, we use cross-view observations where the locators appear on opposite sides of the same target.

Overall, geometric verification removes clearly inconsistent views and reduces unnecessary MLLM queries. The remaining candidates are then jointly examined by the MLLM, which performs the final relation verification under the complete instruction and visual context.

\subsection{MLLM--SAM Affordance Grounding}

At each stage of HAL, we employ an MLLM--SAM pipeline to localize actionable regions in the selected views. Given an input view, the MLLM receives the original instruction augmented with an affordance-aware functional cue and predicts a tight bounding box around the corresponding actionable part. The prompt is provided below.

\begin{quote}
\small
\ttfamily
\raggedright

Given the query \{\}, locate the corresponding interactable part in the image and return a tight bounding box around it. Typical interactable parts include knobs, handles, switches, and
latches. The prediction should cover the local actionable part itself rather than the entire object, unless the whole object is explicitly specified as the actionable target.

Before returning a box, verify that the candidate is visually present in the current view and consistent with the query in both local appearance and surrounding context. Reject boxes covering the whole object body, nearby irrelevant objects, broad background regions, or parts that only weakly match the query. If multiple candidates are visible, select the most precise and semantically consistent one. If the target part is occluded, too small, too blurry, or insufficiently supported by the visual evidence, return no box.

Return JSON only, without any additional text or Markdown. Use the format \{"box":[x1,y1,x2,y2]\}. If no valid target is found, return \{"box":null\}.

\par
\end{quote}

The predicted bounding box is used as a prompt for SAM~\citep{sam2} to obtain a fine-grained 2D affordance mask. We then map the mask to the global 3D scene using the calibrated camera parameters and the corresponding depth map to get the final 3D support. 

\section{B. Additional Experimental Results}

\subsection{Effect of Region-level Projection Refinement}

We evaluate the effect of the rendered-view budget in Region-level Projection Refinement (RPR), with results reported in Table~\ref{tab:rpr_views}. Compared with the baseline without RPR, increasing the number of rendered views consistently improves localization performance. Specifically, $\mathrm{AP}_{50}$ increases from 11.26 to 13.52, while mIoU improves from 23.51 to 25.19. Considering the trade-off between performance and computational cost, we use nine rendered views as the default setting.

\begin{figure}[tbh]
    \centering
    \includegraphics[width=\linewidth]{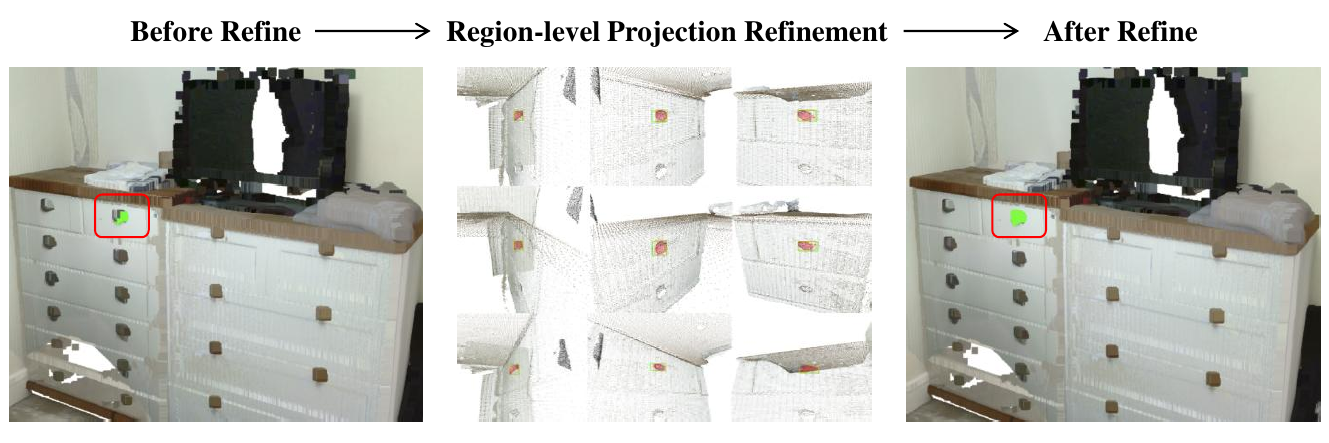}
    \caption{Visualization of the Region-level Projection Refinement (RPR) process.}
    \label{fig:rpr_visualization}
\end{figure}

Figure~\ref{fig:rpr_visualization} further presents an example of RPR. By providing complementary observations of local affordance regions, RPR recovers regions missed in real views and produces more complete and spatially coherent masks, demonstrating the effectiveness of projection-based refinement.

\begin{table}[tbh]
\centering
\caption{
Ablation of Region-level Projection Refinement (RPR) with varying numbers of rendered views.
}
\label{tab:rpr_views}
\begin{tabular}{lccc}
\toprule
Setting & AP$_{50}$ & AP$_{25}$ & mIoU \\
\midrule
No refine & 11.26 & 26.59 & 23.51 \\
3 views & 12.39 & 26.05 & 23.97 \\
9 views & 13.39 & 27.14 & 24.84 \\
18 views & \textbf{13.52} & \textbf{28.20} & \textbf{25.19} \\
\bottomrule
\end{tabular}
\end{table}

\begin{figure*}[t]
    \centering
    \includegraphics[width=\textwidth]{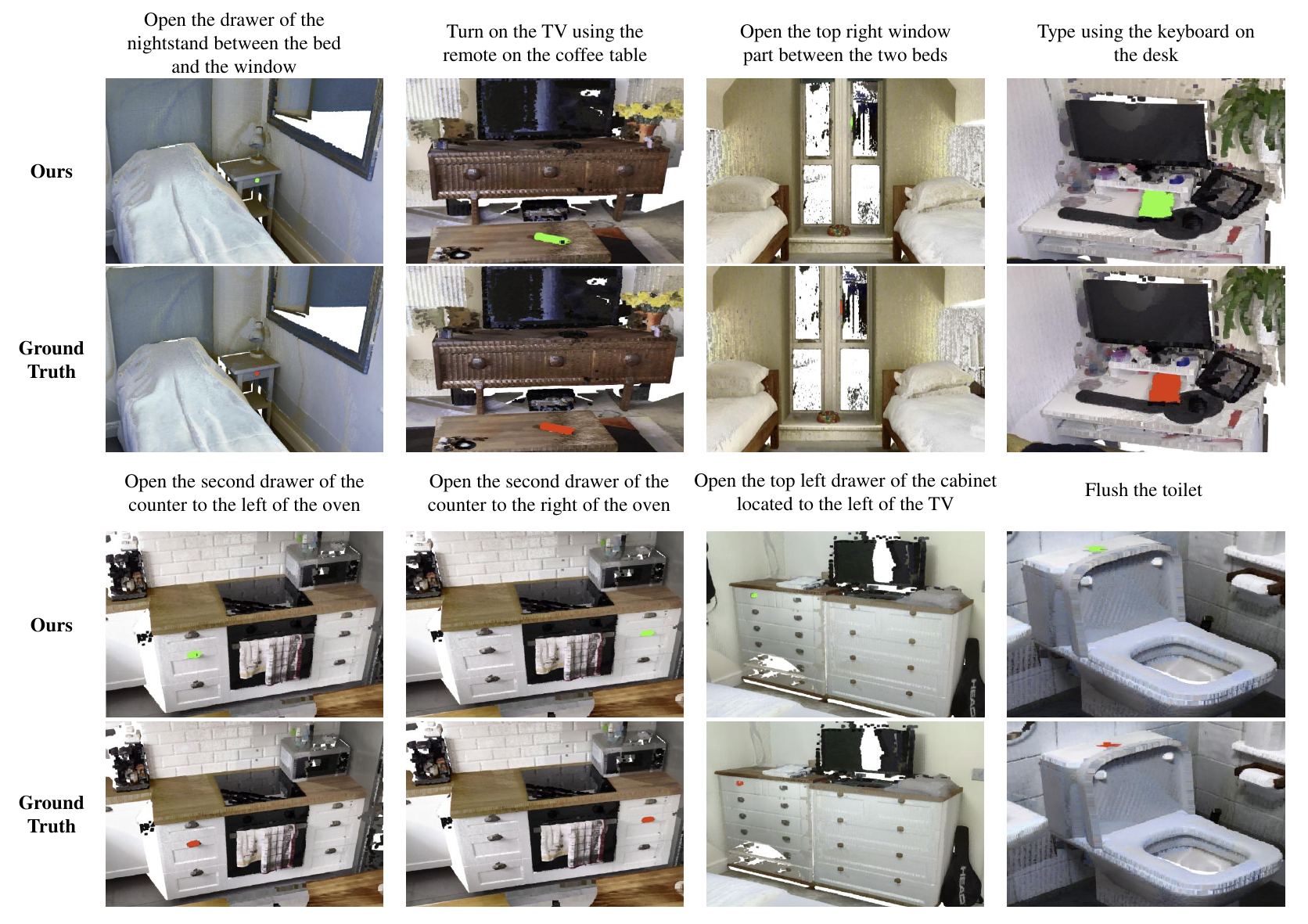}
    \caption{
    Qualitative results on SceneFun3D. For each task, the top row shows our prediction in green, and the bottom row shows the ground-truth affordance mask in red.
    }
    \label{fig:supp_qualitative_results}
\end{figure*}

\begin{figure*}[tbh]
    \centering
    \includegraphics[width=0.98\textwidth]{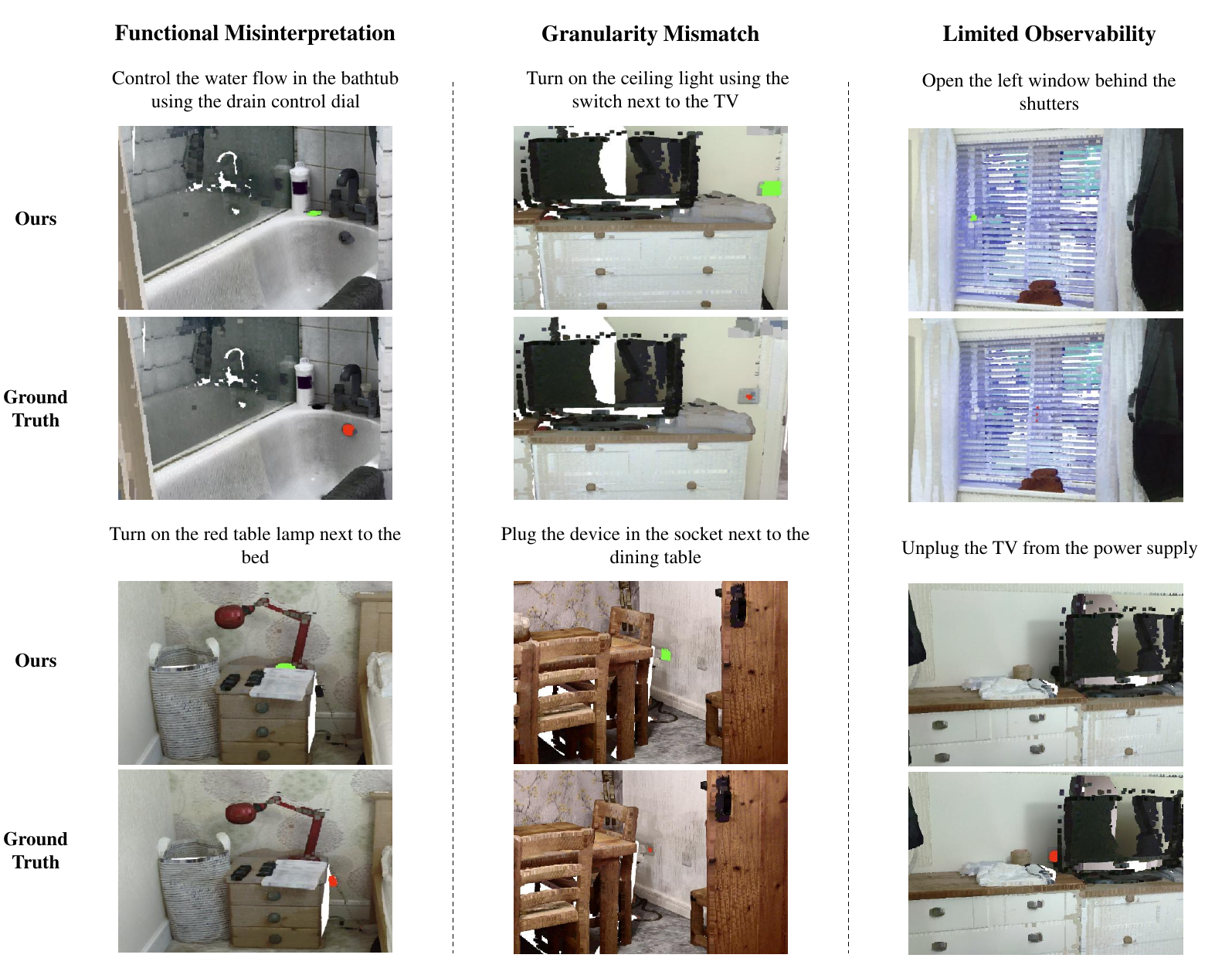}
    \caption{
   Representative failure cases on SceneFun3D. Each column illustrates a distinct challenge: functional misinterpretation, granularity mismatch, and limited observability. For each task, the top row shows our prediction in green, and the bottom row shows the ground-truth affordance region in red.
    }
    \label{fig:supp_failure_case}
\end{figure*}

\subsection{Effect of Contextual Views}

To assess whether contextual views contribute to affordance localization beyond target filtering, we replace the relation-consistent observations provided by CVC to HAL with target-only views. This variant focuses on observing the target itself without preserving relation-consistent view curation. As shown in Table~\ref{tab:contextual_views}, the replacement reduces AP$_{50}$ from 13.39 to 9.40 and mIoU from 24.84 to 18.40. GT Recall, defined as the fraction of queries for which at least one selected view contains the ground-truth affordance region, also decreases from 0.94 to 0.85. These results support the role of CVC in providing contextual observations for subsequent affordance localization, beyond identifying the correct target.

\begin{table}[t]
    \centering
    \caption{Ablation of relation-consistent view curation. GT Recall measures the fraction of queries for which at least one selected view contains the ground-truth affordance region.}
    \label{tab:contextual_views}
    \setlength{\tabcolsep}{4pt}
    \small
    \begin{tabular}{lccc}
        \hline
        View Setting & AP$_{50}$ & mIoU & GT Recall \\
        \hline
        Target-only views
        & 9.40 & 18.40 & 0.85 \\
        Relation-consistent views
        & \textbf{13.39} & \textbf{24.84} & \textbf{0.94} \\
        \hline
    \end{tabular}
\end{table}

\begin{table}[t]
\centering
\caption{
View-selection comparison on the validation split under a 50-view budget. $\dagger$ denotes reproduced results.
}
\label{tab:view_efficiency}

\small
\renewcommand{\arraystretch}{1.08}
\setlength{\tabcolsep}{7.0pt}

\begin{tabular}{@{}lccc@{}}
\toprule
Method
& GT Recall
& Eff.\ Ratio
& Avg.\ Views \\
\midrule
Fun3DU$^{\dagger}$     & 0.83 & 0.48 & 48.4 \\
ThinkAfford$^{\dagger}$  & 0.90 & 0.40 & 50.0 \\
TASA$^{\dagger}$       & 0.92 & 0.24 & 50.0 \\
SpatialAfford           & \textbf{0.94}  & \textbf{0.56} & 39.6 \\
\bottomrule
\end{tabular}
\end{table}

\subsection{View Selection Efficiency}

View selection directly affects both affordance coverage and computational cost. We therefore compare SpatialAfford with existing methods under a maximum budget of 50 views, as reported in Table~\ref{tab:view_efficiency}. GT Recall measures the proportion of queries for which at least one selected view contains the ground-truth affordance, while Eff. Ratio measures the proportion of selected views containing it.

SpatialAfford achieves the highest GT Recall of 0.94 and Eff. Ratio of 0.56 while selecting only 39.6 views on average. In contrast, ThinkAfford~\citep{thinkafford} and TASA~\citep{tasa} exhaust the full 50-view budget but obtain lower effective ratios. Although TASA reaches a GT Recall of 0.92, only 24\% of its selected views contain the target affordance, indicating limited view-selection efficiency. Fun3DU~\citep{fun3du} achieves a relatively high Eff. Ratio of 0.48, but its GT Recall remains limited to 0.83, suggesting insufficient coverage across queries. These results show that SpatialAfford selects more informative observations, achieving higher affordance coverage with fewer redundant views.

\subsection{Cross-Dataset Evaluation}

To further assess generalization beyond SceneFun3D, we evaluate on the part-level queries of Anywhere3D~\citep{anywhere3d}, which require localizing specific object parts from language descriptions. Unlike its original evaluation setting with ground-truth object boxes and captions, we use only the query, RGB-D videos, camera parameters, and reconstructed point clouds. As shown in Table~\ref{tab:anywhere3d}, SpatialAfford improves mIoU from 4.61 to 10.46, Acc@0.25 from 4.68 to 16.48, and Acc@0.50 from 0.56 to 4.12. The consistent improvements across all reported metrics provide further evidence that the benefits of our framework extend beyond SceneFun3D to part-level grounding. These results reflect transfer under the adapted protocol rather than a direct comparison with the original box-guided evaluation.

\begin{table}[tbh]
    \centering
    \caption{Part-level grounding results on Anywhere3D without ground-truth object boxes or captions. All metrics are reported in percentages.}
    \label{tab:anywhere3d}
    \setlength{\tabcolsep}{8pt}
    \renewcommand{\arraystretch}{1.15}
    \begin{tabular}{lccc}
        \hline
        Method & mIoU & Acc@0.25 & Acc@0.50 \\
        \hline
        Fun3DU
        & 4.61 & 4.68 & 0.56 \\
        SpatialAfford
        & \textbf{10.46} & \textbf{16.48} & \textbf{4.12} \\
        \hline
    \end{tabular}
\end{table}

\begin{table*}[tbh]
    \centering
    \caption{Performance on spatially ambiguous query subsets.}
    \label{tab:spatial_ambiguity}
    \setlength{\tabcolsep}{6pt}
    \small
    \begin{tabular}{lcccccc}
        \hline
        & \multicolumn{2}{c}{AP$_{50}$}
        & \multicolumn{2}{c}{AP$_{25}$}
        & \multicolumn{2}{c}{mIoU} \\
        \cline{2-3}\cline{4-5}\cline{6-7}
        Subset
        & Fun3DU & SpatialAfford
        & Fun3DU & SpatialAfford
        & Fun3DU & SpatialAfford \\
        \hline
        All
        & 5.61 & \textbf{13.39}
        & 18.98 & \textbf{27.14}
        & 17.24 & \textbf{24.84} \\
        Relation-required
        & 5.16 & \textbf{12.49}
        & 16.85 & \textbf{25.02}
        & 15.81 & \textbf{23.44} \\
        Multiple candidates
        & 5.41 & \textbf{13.04}
        & 18.03 & \textbf{26.31}
        & 16.94 & \textbf{24.47} \\
        Non-relation-required
        & 6.82 & \textbf{15.87}
        & 25.02 & \textbf{33.07}
        & 21.12 & \textbf{28.61} \\
        \hline
    \end{tabular}
    
\end{table*}

\subsection{Performance on Spatially Ambiguous Queries}

To examine the effectiveness of spatial reasoning and target disambiguation, we compare SpatialAfford with Fun3DU on relation-required queries and queries involving multiple candidate instances. These subsets capture two sources of ambiguity: resolving relational constraints in the instruction and distinguishing among candidate instances in the scene. As shown in Table~\ref{tab:spatial_ambiguity}, SpatialAfford consistently improves AP$_{50}$, AP$_{25}$, and mIoU across the evaluated subsets. On relation-required queries, it improves AP$_{50}$ from 5.16 to 12.49 and mIoU from 15.81 to 23.44. The relative mIoU improvement is larger than that on non-relation-required queries (48.3\% vs.\ 35.5\%), supporting the value of explicit spatial reasoning. On queries involving multiple candidates, SpatialAfford improves AP$_{50}$ from 5.41 to 13.04 and mIoU from 16.94 to 24.47. Together, these results support the effectiveness of relation-aware target reasoning and hierarchical localization in spatially ambiguous settings.

\subsection{Runtime Analysis}

Table~\ref{tab:runtime_breakdown} reports the average inference time per query, decomposed across CVC and HAL. EVG and RGF denote Entity-consistent View Grouping and Relation-guided Group Filtering, while TCD, HRO, and RPR denote Target-level Coarse Discovery, Hypothesis-level Re-observation, and Region-level Projection Refinement, respectively. SpatialAfford requires 35.1 seconds per query with Molmo-8B~\citep{molmo} and 150.2 seconds with Qwen3-VL-8B-Thinking~\citep{qwen3vl}, slightly higher than the 28.0 and 127.4 seconds required by Fun3DU under the corresponding backends.

Most of the runtime is incurred by TCD and HRO, which repeatedly invoke the MLLM for affordance discovery and hypothesis-level localization. Their combined runtime decreases from 123.5 seconds with Qwen3-VL-8B-Thinking to 15.6 seconds with Molmo-8B, accounting for most of the reduction in total inference time. These results indicate that the efficiency of SpatialAfford depends strongly on the underlying MLLM, while repeated view-wise inference in HAL remains the primary computational bottleneck. More efficient MLLMs, parallel view processing, and adaptive early stopping could further reduce the inference cost.

\begin{table}[t]
\centering
\caption{
Average inference time per query with different MLLM backends. Module-wise runtimes are reported for SpatialAfford, with Fun3DU included for overall comparison. All runtimes are in seconds. $\dagger$ denotes reproduced results.
}
\label{tab:runtime_breakdown}

\small
\renewcommand{\arraystretch}{1.08}
\setlength{\tabcolsep}{2.8pt}

\begin{tabular}{lccccccc}
\toprule
\multirow{3}{*}{MLLM}
& \multicolumn{6}{c}{SpatialAfford}
& \multicolumn{1}{c}{Fun3DU$^{\dagger}$} \\
\cmidrule(lr){2-7}
\cmidrule(lr){8-8}
& \multicolumn{2}{c}{CVC}
& \multicolumn{3}{c}{HAL}
& \multirow{2}{*}{Total}
& \multirow{2}{*}{Total} \\
\cmidrule(lr){2-3}
\cmidrule(lr){4-6}
& EVG & RGF & TCD & HRO & RPR & & \\
\midrule
Molmo-8B
& 12.9 & 6.3 & 7.6 & 8.0 & 0.3
& 35.1 & 28.0 \\

Qwen3-8B
& 13.9 & 12.5 & 62.9 & 60.6 & 0.3
& 150.2 & 127.4 \\
\bottomrule
\end{tabular}
\end{table}

\subsection{Qualitative Results}
Figure~\ref{fig:supp_qualitative_results} presents qualitative results across diverse indoor scenes and task instructions. SpatialAfford accurately localizes fine-grained actionable regions with varying shapes, scales, and spatial distributions under different scene layouts and relational constraints. The predicted masks closely align with ground-truth annotations in both location and extent, even when the affordance regions are small, irregular, or only partially visible. SpatialAfford also distinguishes the intended functional component from adjacent and visually similar parts, such as a specific handle among multiple cabinet or drawer handles. These results demonstrate its effectiveness across challenging affordance grounding scenarios.

Figure~\ref{fig:supp_failure_case} presents representative failure cases involving \textit{functional misinterpretation}, \textit{granularity mismatch}, and \textit{limited observability}. Functional misinterpretation occurs when current MLLMs fail to infer how an object is operated and consequently identify an incorrect actionable part, even when clear visual evidence is available. Granularity mismatch arises when the model recognizes the relevant object or surface but predicts a region coarser than the desired functional component. Limited observability occurs when the affordance region is extremely small, severely occluded, or barely visible, leaving insufficient evidence for reliable localization. These failures mainly reflect the limited fine-grained reasoning capabilities of current MLLMs and the incomplete visual evidence available from passive observations. Stronger multimodal reasoning and active viewpoint acquisition may further improve performance in such cases.

\end{document}